\documentclass{article}

\usepackage{arxiv}

\usepackage[utf8]{inputenc}
\usepackage[T1]{fontenc}
\usepackage{hyperref}
\usepackage{url}
\usepackage{booktabs}
\usepackage{amsmath}
\usepackage{amsfonts}
\usepackage{amssymb}
\usepackage{nicefrac}
\usepackage{microtype}
\usepackage{graphicx}
\usepackage{natbib}
\usepackage{doi}
\usepackage{multirow}
\usepackage{array}
\usepackage{xcolor}
\usepackage{subcaption}
\usepackage{bm}

\newcommand{\blue}{\textcolor{black}}

\title{
RAGOR-CT: Learning Where and How to Retrieve 
Organ-Specific Evidence via Reinforcement Learning 
for 3D CT Radiology Report Generation
}

\author{
    Ling Chen$^{1}$,
    Ruoxi Yang$^{1}$,
    Ruinan Jin$^{1}$,
    Sifan Song$^{2}$,
    Pengfei Jin$^{3}$,\\
    Michael Bodell$^{1}$,
    Rehab Naeem Khalid$^{4}$,
    Quirin D. Strotzer$^{5}$,
    Dufan Wu$^{1,*}$\\[8pt]
    \small{$^{1}$The Ohio State University, Columbus, OH, USA}\\
    \small{$^{2}$Xi'an Jiaotong-Liverpool University, Suzhou, China}\\
    \small{$^{3}$Massachusetts General Hospital, Boston, MA, USA}\\
    \small{$^{4}$SUNY Upstate Medical University, Syracuse, NY, USA}\\
    \small{$^{5}$University of Regensburg, Regensburg, Germany}\\[6pt]
    \small{$^{*}$Corresponding author}
}

\date{}

\renewcommand{\headeright}{A Preprint}
\renewcommand{\undertitle}{A Preprint}
\renewcommand{\shorttitle}{
    RAGOR-CT: Retrieval-Augmented 3D CT Report Generation
}

\hypersetup{
    pdftitle={
        RAGOR-CT: Learning Where and How to Retrieve
        Organ-Specific Evidence via Reinforcement Learning
        for 3D CT Radiology Report Generation
    },
    pdfauthor={
        Ling Chen, Ruoxi Yang, Ruinan Jin, Sifan Song,
        Pengfei Jin, Michael Bodell, Rehab Naeem Khalid,
        Quirin D. Strotzer, Dufan Wu
    },
    pdfsubject={
        3D CT Radiology Report Generation
    },
    pdfkeywords={
        3D CT,
        Radiology Report Generation,
        Retrieval-Augmented Generation,
        Organ-wise Retrieval,
        Adaptive Evidence Selection,
        Reinforcement Learning
    },
    colorlinks=true,
    linkcolor=blue,
    citecolor=blue,
    urlcolor=blue
}

\begin{document}

\maketitle


\begin{abstract}
Generating clinically accurate reports from 3D computed tomography (CT) requires capturing patient-specific findings across multiple anatomical regions. Although retrieval-augmented generation (RAG) provides complementary clinical context, retrieved passages may contain mismatched findings, and query relevance does not guarantee usefulness for report generation. We propose \textbf{RAGOR-CT} (\emph{Retrieval-Augmented Generation with Organ-wise Reinforcement Learning for CT Radiology Report Generation}), a four-stage framework that jointly learns \emph{where and how to retrieve} and how to use the selected evidence. First, global and organ-specific CT features are extracted and projected into visual tokens. Second, a frozen base generator combines these tokens with a report-generation prompt to produce a draft report, from which organ-level queries are extracted. Third, organ-wise image and text retrieval identifies candidate evidence from a training-only memory using a trained clinical reranker. Text queries are matched against generated reports from training samples, while the corresponding ground truth reports are retrieved. A shared router selects image-based evidence, text-based evidence, or no external evidence for each organ. Fourth, a retrieval-conditioned generator integrates the selected evidence with the original visual tokens and prompt to produce a complete report. The clinical reranker is first trained to maximize clinical agreement of the retrieved content with the current study. The router and retrieval-conditioned generator are trained jointly using reinforcement learning. Clinical rewards with group relative advantages are used for the router. The generator is optimized using supervised cross-entropy and clinical and language rewards with decoupled group-relative normalization. Experiments on CT-RATE, RAD-ChestCT and Merlin demonstrate the effectiveness of RAGOR-CT for both chest and abdominal CT report generation.

\end{abstract}


\section{Introduction}
\label{sec:intro}

Radiology report generation (RRG) for 3D computed tomography (CT)
translates volumetric images into descriptions of clinically relevant
findings and impressions~\cite{hamamci2024ct2rep,Bai2024M3DA3,hamamci2026generalist,blankemeier2026merlin}.
The task requires identifying abnormalities across many slices,
associating them with anatomical regions, and summarizing them in a
coherent report~\cite{chen2025large,kyung2026regionawaremultimodallargelanguage}.
Recent advances in visual representations~\cite{Wald2026,cao2025boosting},
efficient visual context modeling~\cite{suprijadi2026resolution,liang2026orca},
and clinically guided generation~\cite{wang2026astrageneralizablereportgeneration,myronenko2026nvreasonct3dvisuallanguage,roschewitz2026radagenttoolusingaiagent}
have improved RRG.
The generated reports must capture clinically accurate findings, not merely producing fluent language.

Retrieval-augmented generation (RAG) supplements visual features with
clinical descriptions from existing similar cases~\cite{lewis2020retrieval,song2024lab,park2026ra}.
Retrieved reports provide examples of relevant findings and additional
context for generation, where evidence is organized around organs or
detected abnormalities~\cite{liang2026embeddingbottleneckadaptiveretrievalaugmented,yang-etal-2026-cpr,maye-lasserre-etal-2026-generating}
and incorporated into reasoning and report refinement~\cite{mao2026ct,lin2026march}.
Adaptive retrieval further supports acquiring information only when
needed~\cite{asai2024self, jeong-etal-2024-adaptive}.

Retrieving clinically relevant contents is important in RAG-based RRG, otherwise it may instead deteriorate the performance by introducing incorrect context~\cite{maye-lasserre-etal-2026-generating,liang2026selfcue,liang2026embeddingbottleneckadaptiveretrievalaugmented,yang-etal-2026-cpr}. Image similarity does not guarantee matching pathology, while text
retrieval depends on the accuracy and completeness of its generated query.
Directly matching an incomplete draft to reference sentences may favor
descriptions that repeat the model's existing predictions.
Evidence needs can also vary across organs within the same examination.
A suitable strategy should therefore learn \emph{where} to retrieve by
selecting organs and \emph{how} to retrieve by choosing image or text
search, while retaining the option to skip retrieval.
Because query relevance does not guarantee usefulness to the generator,
retrieval decisions should be evaluated by their effect on the final
report rather than candidate similarity alone.

We propose \textbf{RAGOR-CT}, a framework that jointly learns organ-wise
retrieval and report generation through reinforcement learning (RL).
Given global and organ-specific CT features, a shared router selects
image-to-image retrieval, text-to-text retrieval, or no retrieval for
each organ. 
Image retrieval returns reference paragraphs from visually similar
training cases.
Text retrieval matches the current organ description against descriptions
generated by the same frozen base model for training cases, returning
their paired ground-truth organ paragraphs as evidence.
A clinical reranker then selects one evidence paragraph for each
retrieved organ.
The generator combines the selected evidence with the original CT
features to produce a complete report.
The retrieval database only contains training cases and no reference
reports from the same patient are needed.

To connect retrieval decisions with report quality, we jointly optimize
the router and generator using online sampled reports with
reward-driven generation and information acquisition~\cite{delbrouck2022improving,jin2025search}.
Learning signals are derived from groups of sampled reports~\cite{shao2024deepseekmathpushinglimitsmathematical},
with organ- and report-level clinical rewards guiding the router.
The generator is optimized with clinical and language rewards, normalized
separately before combination~\cite{liu2026gdpogrouprewarddecouplednormalization},
together with supervised report loss.
Both components learn from the same sampled reports, allowing evidence
selection and use to adapt together while the visual encoders and
clinical reranker remain frozen.

Our main contributions are as follows:
\begin{itemize}
    \item We introduce an organ-wise RAG framework that learns
    \emph{where and how to retrieve} for 3D CT reporting, combining
    adaptive retrieval decisions, paired reference evidence, and
    clinical reranking to support complete report generation.

    \item We develop joint online RL for the router and report
    generator, aligning retrieval with final report quality through
    organ- and report-level clinical rewards for routing and clinical
    and language rewards for report generation.

    \item Experiments on CT-RATE~\cite{hamamci2026generalist} and
    Merlin~\cite{blankemeier2026merlin} demonstrate the effectiveness
    of RAGOR-CT for chest and abdominal CT report generation, while
    evaluation on RAD-ChestCT~\cite{draelos2021machine} demonstrates
    external generalization.
\end{itemize}
\section{Related Work}
\label{sec:formatting}

\subsection{Radiology Report Generation}
\label{sec:rw_rrg}

Early radiology report generation methods primarily focus on 2D chest
X-rays, modeling report structure with memory-augmented Transformers,
as in R2Gen~\cite{chen2020generating}, or aligning visual features with
a frozen large language model (LLM), as in R2GenGPT~\cite{WANG2023100033}.
For 3D CT, CT2Rep~\cite{hamamci2024ct2rep} combines autoregressive report
generation with longitudinal information.
Multimodal approaches include M3D~\cite{Bai2024M3DA3} and
CT-CHAT~\cite{hamamci2026generalist} for volumetric image understanding
and report generation, and Merlin~\cite{blankemeier2026merlin} for
transferable representations from abdominal CT images and reports.
To capture local findings, Reg2RG~\cite{chen2025large} combines local
and global features through region--report alignment, while
MedRegion-CT~\cite{kyung2026regionawaremultimodallargelanguage} uses
region-aware tokenization and pseudo-mask guidance.
COLIPRI~\cite{Wald2026}, ViSD-Boost~\cite{cao2025boosting}, and
SuPreM~\cite{li2024well} further improve volumetric representations
through pretraining.
{Our work complements these representation and grounding approaches by
learning which organs benefit from external evidence and how to
retrieve it.}

\subsection{Retrieval-Augmented Generation}
\label{sec:rw_rag}

RAG uses information from an external
corpus to support language generation~\cite{lewis2020retrieval}.
Adaptive approaches learn when to retrieve and evaluate outputs through
self-reflection (Self-RAG~\cite{asai2024self}), or select retrieval
strategies according to question complexity
(Adaptive-RAG~\cite{jeong-etal-2024-adaptive}).
In radiology, LaB-RAG~\cite{song2024lab} combines predicted finding
labels with retrieved reports to guide generation.
For 3D CT, CT-Agent~\cite{mao2026ct} integrates anatomical reasoning
tools with examples retrieved from memory.
Organ-wise approaches include
AdaRAG-CT~\cite{liang2026embeddingbottleneckadaptiveretrievalaugmented},
which supplements visual features with textual evidence and learns
retrieval timing during decoding, and
CPR-RAG~\cite{yang-etal-2026-cpr}, which reranks candidates using
clinical priors and removes uninformative normal descriptions from
the retrieved context.
{Rather than relying on candidate relevance alone, our approach optimize the retrieval with report generation jointly using clinical rewards from generated reports.}

\begin{figure*}[t]
    \centering
    \includegraphics[width=\textwidth]{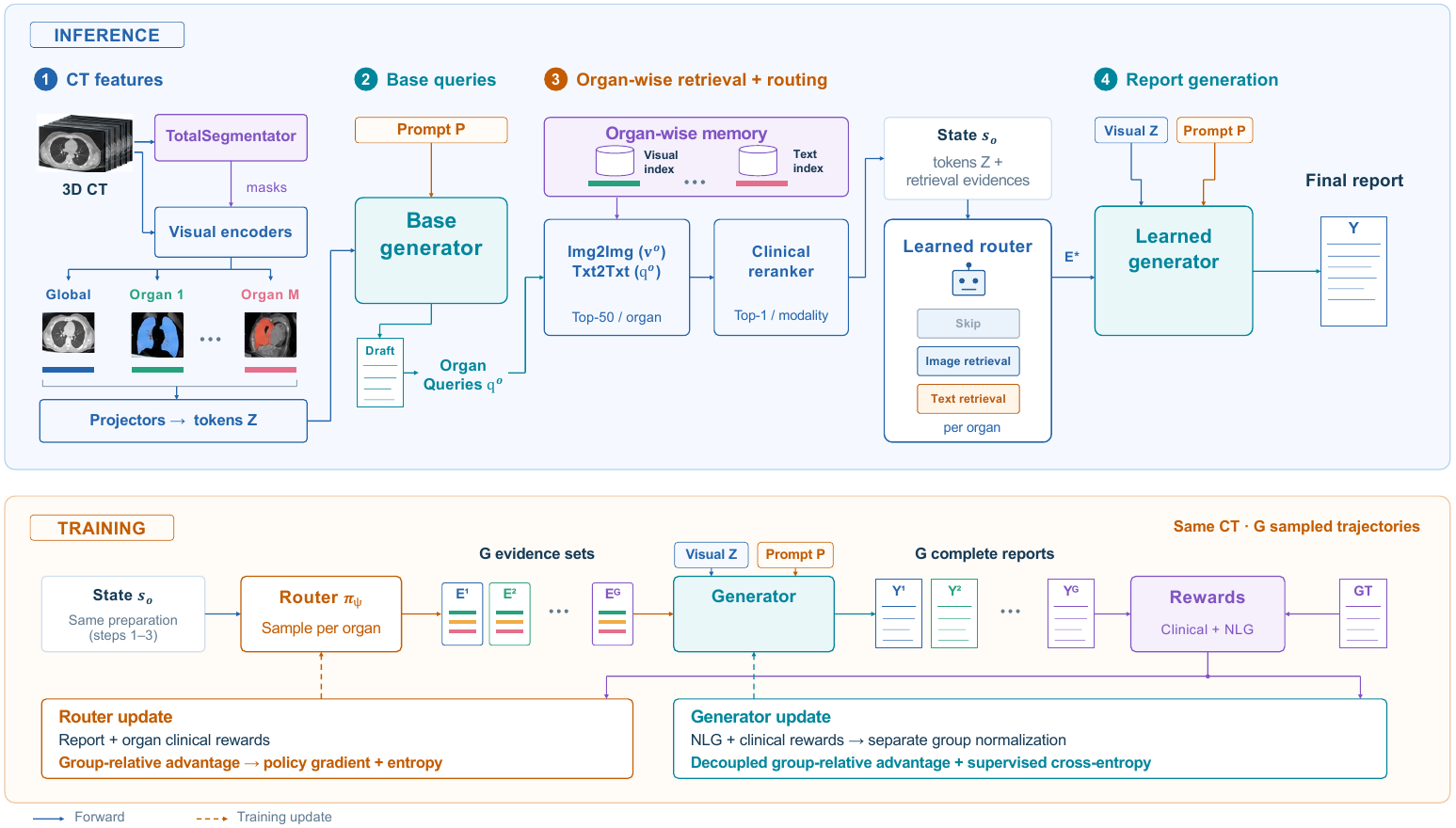}

    \caption{\textbf{Overview of RAGOR-CT.}
    \textbf{Top: inference.} Global and organ-specific CT features
    are projected into visual tokens. A base generator produces
    a draft report and organ-level queries. Image-to-image and
    text-to-text retrieval, followed by clinical reranking,
    provides one evidence candidate per organ and modality.
    The learned router selects image-based evidence, text-based
    evidence, or no evidence through argmax selection. The generator
    combines the selected evidence with the visual tokens and
    prompt to produce a complete report.
    \textbf{Bottom: joint training.} For the same CT, the router
    samples $G$ evidence configurations, and a shared generator
    produces $G$ reports. Report- and organ-level clinical rewards
    guide the router through group-relative policy gradients
    and entropy regularization. The generator is optimized using
    separately normalized clinical and NLG rewards, together with
    supervised cross-entropy on the reference report.
    }
    \label{fig:overview}

\end{figure*}

\subsection{Reinforcement Learning}
\label{sec:rw_rl}

RL uses reward feedback to optimize generated
outputs beyond token-level supervision.
Group Relative Policy Optimization
(GRPO)~\cite{shao2024deepseekmathpushinglimitsmathematical} estimates
advantages by comparing rewards within groups of sampled responses,
without a separate value model.
Group reward-Decoupled Normalization Policy Optimization
(GDPO)~\cite{liu2026gdpogrouprewarddecouplednormalization} supports
multiple rewards by normalizing each separately before combining
their advantages.
In 3D CT reporting,
Astra~\cite{wang2026astrageneralizablereportgeneration} uses clinical
rewards to improve diagnostic consistency across anatomical regions,
while NV-Reason-CT~\cite{myronenko2026nvreasonct3dvisuallanguage} applies
GRPO with verifiable rewards based on chest and abdominal abnormalities.
RadAgent~\cite{roschewitz2026radagenttoolusingaiagent} learns diagnostic
tool selection and use for stepwise CT interpretation and report
generation.
{Our work jointly optimizes organ-wise retrieval and report generation
using the same online sampled reports.
Organ- and report-level clinical rewards guide the router's retrieval
and modality decisions, while clinical and language rewards optimize
the generator, allowing evidence selection and use to adapt together.}
\section{Methodology}
\label{sec:methodology}

\subsection{Overview}
\label{sec:method_overview}

We propose \textbf{RAGOR-CT}, an organ-wise retrieval-augmented
framework that jointly learns evidence selection and 3D CT report
generation. As shown in Fig.~\ref{fig:overview}, the framework
consists of visual feature extraction, base report generation,
organ-wise retrieval and routing, and retrieval-conditioned
report generation. The upper part shows the inference pipeline,
while the lower part illustrates joint training.

Given a CT volume $\mathbf{X}_i$ from study $i$, TotalSegmentator~\cite{wasserthal2023totalsegmentator} provides organ masks. Frozen visual encoders~\cite{hamamci2026generalist,cao2025boosting,blankemeier2026merlin,li2024well} extract a global feature $\mathbf{v}_i^g\in\mathbb{R}^{d_g}$ and organ-specific features $\{\mathbf{v}_i^o\in\mathbb{R}^{d_o}\}_{o\in\mathcal{O}}$, where $\mathcal{O}$ is the set of organs, $M=|\mathcal{O}|$ is the number of organs, and $d_g$ and $d_o$ are the corresponding feature dimensions.

Independent projectors map both global and organ-specific features into the LLM embedding space:
\begin{equation}
    \mathbf{z}_i^b=f_b(\mathbf{v}_i^b),
    \qquad b\in\{g\}\cup\mathcal{O},
    \label{eq:visual_projection}
\end{equation}
where $f_b$ is the projector for feature type $b$, and $\mathbf{z}_i^b$ is the resulting visual token. The $M+1$ visual tokens form $\mathbf{Z}_i=\{\mathbf{z}_i^b\}_{b\in\{g\}\cup\mathcal{O}}$.

We insert $\mathbf{Z}_i$ into the report generation prompt $P$ to form multimodal input $\widetilde{P}_i$. A frozen base generator uses $\widetilde{P}_i$ to produce a draft report $\widehat{Y}_{0,i}$. Organ-specific queries are extracted from the draft and used together with the organ visual features to retrieve evidence from training cases. After clinical reranking, a shared router selects image-based evidence, text-based evidence, or no retrieval for each organ.

The final generator combines the original visual features, the report-generation prompt, and the selected evidence to the final report. During joint training, multiple retrieval configurations are sampled for the same CT. Report- and organ-level clinical rewards optimize the router, while clinical and language rewards, together with supervised cross-entropy, optimize the generator.

\subsection{Organ-specific Clinical Evidence Retrieval}
\label{sec:organ_retrieval}

\subsubsection{Dual-Modality Organ Retrieval}
\label{sec:dual_modal_retrieval}

\blue{Let $\mathcal{A}_o(\cdot)$ denote a rule-based organ-specific text extraction function that extracts the text associated with organ 
$o$, and let $T(\cdot)$ denote a frozen CXR-BERT text encoder\cite{hamamci2026generalist}.}   The query
for study $i$ and its embedding are:
\begin{equation}
    q_i^o=\mathcal{A}_o(\widehat{Y}_{0,i}),
    \qquad \mathbf{q}_i^o=T(q_i^o).
    \label{eq:organ_query}
\end{equation}
We build the retrieval memory from training studies only.
For each study $j$ and organ $o$, we store its visual feature
$\mathbf{v}_j^o$, generated  organ-specific description embedding
$\mathbf{t}_j^o=T(\mathcal{A}_o(\widehat{Y}_{0,j}))$, and paired organ-specific
reference paragraph $Y_j^{o,*}=\mathcal{A}_o(Y_j^*)$, where
$Y_j^*$ is the reference report. The same frozen base generator
produces descriptions for both query and memory cases.

Cosine similarity was used for preliminary image-to-image and text-to-text retrieval:
\begin{equation}
    s_{i,j}^{\mathrm{o, img}}
        =\operatorname{cos}(\mathbf{v}_i^o,\mathbf{v}_j^o),
    \qquad
    s_{i,j}^{\mathrm{o, txt}}
        =\operatorname{cos}(\mathbf{q}_i^o,\mathbf{t}_j^o).
    \label{eq:dual_modal_similarity}
\end{equation}
For each organ and modality $m\in\{\mathrm{img},\mathrm{txt}\}$,
we retain the top \blue{$K=50$} training cases as the candidate pool
$\mathcal{C}_{i}^{o,m}$ \cite{lewis2020retrieval}. 
For text retrieval, the generated organ-specific description embedding $\mathbf{t}_j^o$ are used only for matching, while $Y_j^{o,*}$, the paired ground truth organ paragraph of the retrieved training case is returned as evidence. Image retrieval returns the corresponding ground truth paragraph in the same way. 


\subsubsection{Clinically Aware Reranking}
\label{sec:clinical_reranking}

Cosine similarity retrieves related cases but does not directly measure
clinical agreement. We therefore train a shared multilayer perceptron (MLP) reranker $R_\phi$,
where $\phi$ denotes its parameters. For candidate
$j\in\mathcal{C}_{i}^{o,m}$, we encode its reference organ paragraph as
$\mathbf{c}_j^o=T(Y_j^{o,*})$. \blue{The input $\mathbf{r}_{i,j}^{o,m} = [\mathbf{v}_i^o;\mathbf{q}_i^o;\mathbf{c}_j^o;\mathbf{e}_o;\mathbf{e}_m]$, where $\mathbf{v}_i^o$ is the current organ visual feature, $\mathbf{q}_i^o$ is the generated query embedding, $\mathbf{c}_j^o$ is the candidate paragraph embedding, $\mathbf{e}_o\in\{0,1\}^{M}$ is the one-hot indicator of organ $o$, and $\mathbf{e}_m\in\{0,1\}^{2}$ is the one-hot indicator of the retrieval modality $m\in\{\mathrm{img},\mathrm{txt}\}$.} The reranker predicts
$\widehat{f}_{i,j}^{o,m}=R_\phi(\mathbf{r}_{i,j}^{o,m})\in[0,1]$.

The target is the organ-level clinical agreement
$f_{i,j}^o=\operatorname{F1}(\boldsymbol{\ell}_i^o,
\boldsymbol{\ell}_j^o)$, where $\boldsymbol{\ell}_i^o$ and
$\boldsymbol{\ell}_j^o$ are the studies' clinical labels for organ $o$.
We train the reranker on candidate pairs $\mathcal{S}$ using mean
squared error:
\begin{equation}
    \phi^*
    = \arg\min_{\phi}
    \frac{1}{|\mathcal{S}|}
    \sum_{(i,j,o,m)\in\mathcal{S}}
    \left(R_\phi(\mathbf{r}_{i,j}^{o,m})-f_{i,j}^o\right)^2.
    \label{eq:reranker_loss}
\end{equation}
This supervision measures organ-level clinical agreement
between studies, rather than the quality of the whole generated report.

The trained reranker is frozen and selects one paragraph per organ
and retrieval modality:
\begin{equation}
    \begin{aligned}
    j_{i}^{o,m,\star}
        &=\arg\max_{j\in\mathcal{C}_{i}^{o,m}}
          R_{\phi^*}(\mathbf{r}_{i,j}^{o,m}),\\
    E_{i}^{o,m}&=Y_{j_{i}^{o,m,\star}}^{o,*},
    \end{aligned}
    \label{eq:top1_evidence}
\end{equation}
where $j_{i}^{o,m,\star}$ denotes the index of the highest-scoring
candidate for organ $o$ and modality $m$, and $E_{i}^{o,m}$ is its
corresponding ground-truth organ paragraph used as retrieval evidence. Each organ thus has an image-based and a text-based evidence candidate
before routing.

\subsection{Adaptive Retrieval and Report Generation}
\label{sec:adaptive_policy}

The shared router decides which evidence to use for each organ.
Its input is the organ-specific state:
\begin{equation}
    \mathbf{s}^{o}_{i}
    =\left[
    \mathbf{v}_i^g;
    \mathbf{v}_i^o;
    \mathbf{e}_o;
    \mathbf{h}_{i}^{\mathrm{o,img}};
    \mathbf{h}_{i}^{\mathrm{o,txt}}
    \right],
    \label{eq:router_state}
\end{equation}
where $\mathbf{e}_o$ is a one-hot encoding of organ $o$,
and $\mathbf{h}_{i}^{o,m}=T(E_{i}^{o,m})$ is the embedding of the reranked
evidence.

The router, parameterized by $\psi$, predicts
$\pi_\psi(a_{i}^{o}\mid\mathbf{s}_{i}^{o})$,
where $a_{i}^{o}$ denotes the retrieval action for organ $o$
in study $i$:
\[
a_{i}^{o}\in
\mathcal{U}=\{\mathrm{Skip},\mathrm{Img2Img},\mathrm{Txt2Txt}\}.
\]
Img2Img and Txt2Txt select $E_{i}^{o,\mathrm{img}}$ and
$E_{i}^{o,\mathrm{txt}}$, respectively, while Skip uses no
external evidence. The selected paragraphs are labeled
with their corresponding organ names (e.g., lung or heart)
and combined into the retrieval context $E_i$.

The generator models $p_\theta(Y\mid\mathbf{Z}_i,P,E_i)$,
where $Y$ denotes the generated complete radiology report,
$\mathbf{Z}_i$ represents the visual tokens, $P$ is the
report generation prompt, and $E_i$ is the selected retrieval
evidence. Here, $\theta$ denotes the generator's Low-Rank Adaptation (LoRA) parameters \cite{hu2022lora},
while the remaining weights stay frozen during joint training.


At inference, the learned router selects the action with the
highest probability for each organ:
\begin{equation}
    a_{i}^{o,\star}
    =\arg\max_{a\in\mathcal{U}}
    \pi_\psi(a\mid\mathbf{s}_{i}^{o}).
    \label{eq:inference_routing}
\end{equation}
These actions form evidence $E_i^{\star}$, and the learned generator
produces one report by greedy decoding from
$p_\theta(\cdot\mid\mathbf{Z}_i,P,E_i^{\star})$.
\subsection{Joint Optimization of Router and Generator}
\label{sec:joint_optimization}

We jointly train the router and generator. For each training case,
the router samples \blue{$G$} action configurations, resulting in $G$
evidence contexts. The shared generator then produces one
complete report for each context. Omitting the study
index $i$ for simplicity, the samples are
\begin{equation}
    \begin{aligned}
    a^{o,(k)}
        &\sim\pi_\psi(\cdot\mid\mathbf{s}^o),\\
    Y^{(k)}
        &\sim p_\theta(\cdot\mid\mathbf{Z},P,E^{(k)}),
        \qquad k=1,\ldots,G.
    \end{aligned}
    \label{eq:group_rollouts}
\end{equation}
Here, $E^{(k)}$ denotes the selected organ-specific evidence,
$Y^{(k)}$ is the generated report, and $Y^*$ is the reference report.

Inspired by GRPO~\cite{shao2024deepseekmathpushinglimitsmathematical},
we normalize rewards within each case's rollout group.
For a reward vector $\mathbf{r}=(r_1,\ldots,r_G)$, we define:
\begin{equation}
    \mathcal{N}_G(\mathbf{r})_k
    =\frac{r_k-\bar r}{\sigma_{\mathbf{r}}+\epsilon},
    \label{eq:group_normalization}
\end{equation}
where $\bar r$ and $\sigma_{\mathbf{r}}$ are the mean and
standard deviation, and $\epsilon>0$ ensures numerical stability.

\subsubsection{Router Optimization}
\label{sec:router_optimization}

The router learns from the clinical quality of reports generated
with its selected evidence. A frozen clinical label extractor
$C(\cdot)$ measures agreement with the reference report at
report and organ levels. \blue{For CT-RATE, $C(\cdot)$ is a fine-tuned RadBERT ~\cite{yan2022radbert,hamamci2026generalist} classifier covering 18 abnormalities; for Merlin, we fine-tune ModernBERT~\cite{warner2025smarter} covering 30 abnormalities.}
\begin{equation}
    \begin{aligned}
    R_k^{\mathrm{clin}}
        &=\operatorname{F1}\!\left(
            C(Y^{(k)}),C(Y^*)\right),\\
    R_{k,o}^{\mathrm{organ}}
        &=\operatorname{F1}\!\left(
            C(Y^{(k)})|_{\mathcal{I}_o},
            C(Y^*)|_{\mathcal{I}_o}\right),
    \end{aligned}
    \label{eq:clinical_rewards}
\end{equation}
where $C(\cdot)|_{\mathcal{I}_o}$ means the labels that are relevant to organ $o$ only.

For each organ action, we combine the report-level reward
with its corresponding organ-level reward:
\begin{equation}
    R_{k,o}^{\mathrm{router}}
    =\alpha R_k^{\mathrm{clin}}
    +(1-\alpha)R_{k,o}^{\mathrm{organ}},
    \label{eq:router_reward}
\end{equation}
where $\alpha\in[0,1]$ balances whole-report and organ-specific
clinical agreement.

For each organ, we collect the rewards as
$\mathbf{R}_o^{\mathrm{router}}
=(R_{1,o}^{\mathrm{router}},\ldots,R_{G,o}^{\mathrm{router}})$
and compute the advantage
$A_{k,o}^{\mathrm{router}}
=\mathcal{N}_G(\mathbf{R}_o^{\mathrm{router}})_k$.
Thus, rewards are normalized across trajectories separately
for each organ. The router loss is:
\begin{equation}
    \mathcal{L}_{\mathrm{router}}
    =-\frac{1}{GM}
    \sum_{k=1}^{G}\sum_{o\in\mathcal{O}}
    A_{k,o}^{\mathrm{router}}
    \log\pi_\psi(a^{o,(k)}\mid\mathbf{s}^o).
    \label{eq:router_pg}
\end{equation}
Although the advantages are organ-specific, all terms jointly
update the same shared router parameters $\psi$.
To encourage exploration, we also maximize the mean policy
entropy \cite{mnih2016asynchronous}
$\mathcal{H}_{\mathrm{router}}
=\frac{1}{M}\sum_{o\in\mathcal{O}}
\mathcal{H}(\pi_\psi(\cdot\mid\mathbf{s}^o))$,
where $\mathcal{H}$ denotes entropy.

\subsubsection{Generator Optimization}
\label{sec:generator_optimization}

The generator uses the report-level clinical reward
$R_k^{\mathrm{clin}}$ and the natural language generation (NLG) reward $R_k^{\mathrm{NLG}}$.
The latter is a weighted sum of BLEU \cite{papineni2002bleu}, METEOR \cite{banerjee2005meteor}, and ROUGE-L \cite{lin2004rouge}
between the generated and reference reports.

Following the reward-decoupled normalization principle of
GDPO~\cite{liu2026gdpogrouprewarddecouplednormalization},
we normalize the two rewards separately before combining them:
\begin{equation}
    A_k^{\mathrm{gen}}
    =\rho\,\mathcal{N}_G(\mathbf{R}^{\mathrm{NLG}})_k
    +(1-\rho)\,\mathcal{N}_G(\mathbf{R}^{\mathrm{clin}})_k,
    \label{eq:generator_advantage}
\end{equation}
where $\mathbf{R}^{u}=(R_1^{u},\ldots,R_G^{u})$ for
$u\in\{\mathrm{NLG},\mathrm{clin}\}$ and $\rho\in[0,1]$ balances NLG reward and clinical reward.
The generator's policy-gradient loss is:
\begin{equation}
    \mathcal{L}_{\mathrm{RL}}
    =-\frac{1}{G}\sum_{k=1}^{G}
    A_k^{\mathrm{gen}}
    \log p_\theta(Y^{(k)}\mid\mathbf{Z},P,E^{(k)}).
    \label{eq:gdpo_loss}
\end{equation}

We also retain teacher-forced cross-entropy on the current
CT's reference report across all $G$ sampled evidence contexts:
\begin{equation}
    \mathcal{L}_{\mathrm{SFT}}
    =-\frac{1}{G L^*}
    \sum_{k=1}^{G}\sum_{t=1}^{L^*}
    \log p_\theta
    (y_t^*\mid y_{<t}^*,\mathbf{Z},P,E^{(k)}),
    \label{eq:supervised_anchor}
\end{equation}
where $Y^*=(y_1^*,\ldots,y_{L^*}^*)$ is the reference
report and $L^*$ is its length. 

\subsubsection{Joint Objective}
The overall loss is:
\begin{equation}
    \begin{aligned}
    \mathcal{L}_{\mathrm{joint}}={}&
    \lambda_R\mathcal{L}_{\mathrm{router}}
    +\lambda_G\mathcal{L}_{\mathrm{RL}}\\
    &+\lambda_{\mathrm{SFT}}\mathcal{L}_{\mathrm{SFT}}
    -\lambda_H\mathcal{H}_{\mathrm{router}},
    \end{aligned}
    \label{eq:joint_objective}
\end{equation}
where $\lambda$ coefficients balance the loss terms.
Only the router $\psi$ and generator LoRA parameters $\theta$ are updated,
while all other components remain frozen during joint training.
\providecommand{\exptodo}[1]{\textbf{[TODO: #1]}}

\section{Experiments}
\label{sec:experiments}

\subsection{Datasets}
\label{sec:datasets}

We evaluate our method on two chest CT datasets and one abdominal CT dataset.

\textbf{CT-RATE}~\cite{hamamci2026generalist} contains 50,188 reconstructed non-contrast chest CT volumes from 25,692 examinations of 21,304 patients, with paired radiology reports and 18 abnormality labels. We follow the official patient-level split of 47,149 training and 3,039 validation volumes. \blue{After excluding cases for which the required pre-extracted visual features were unavailable, 46,407 training and 2,987 validation volumes remain for our experiments.}

For external chest CT evaluation, we use \textbf{RAD-ChestCT}~\cite{draelos2021machine}, which provides 3,630 publicly released CT volumes from Duke University, with annotations covering 84 abnormalities and 52 anatomical locations. We map compatible abnormality labels to the CT-RATE label space to evaluate cross-institutional generalization.

For abdominal CT, we use \textbf{Merlin}~\cite{blankemeier2026merlin}, which provides 25,494 CT scans from 18,317 patients with paired radiology reports. \blue{Following the official dataset split, we use 15,309 training studies for model development and 5,125 test studies for evaluation. We do not use the validation split.}


\subsection{Implementation Details}
\label{sec:implementation}

We used Llama-3.1-8B-Instruct~\cite{grattafiori2024llama}
as the report-generation backbone and TotalSegmentator~\cite{wasserthal2023totalsegmentator}
to obtain anatomical masks.
For chest CT, CT-CLIP~\cite{hamamci2026generalist}
provided a 512-dimensional global feature, while
ViSD-Boost~\cite{cao2025boosting} extracted 256-dimensional
features for the lungs, heart, esophagus, and aorta.
For abdominal CT, Merlin~\cite{blankemeier2026merlin}
provided a 2048-dimensional global feature, while
SuPreM~\cite{li2024well} extracted 192-dimensional features
for four anatomical groups: hepatobiliary, pancreas--spleen,
genitourinary, and bowel--vascular.
Independent two-layer MLP projectors mapped these features
into the LLM embedding space, producing five visual tokens
per CT.

We first trained the projectors with the LLM frozen, followed by
supervised fine-tuning with LoRA~\cite{hu2022lora}, using rank
$r=128$ and scaling factor $\alpha_{\mathrm{LoRA}}=256$.
The respective learning rates were $10^{-4}$ and $2\times10^{-5}$,
with AdamW and a warmup--cosine schedule. A frozen copy of the
resulting base model generated organ queries. For each organ and
retrieval modality, cosine search retrieved 50 candidates, and the
clinical reranker retained one paragraph before routing.

Joint training sampled $G=4$ routing and report trajectories per CT. Clinical rewards were computed using a fine-tuned RadBERT classifier~\cite{yan2022radbert,hamamci2026generalist} covering 18 abnormalities for CT-RATE. For Merlin, we fine-tuned ModernBERT~\cite{warner2025smarter} to classify 30 clinical findings. The NLG reward combined BLEU-4, METEOR, and ROUGE-L with weights $5/11$, $5/11$, and $1/11$, respectively.
We set $\alpha=0.4$ and $\rho=0.1$ for the router and generator reward combinations, respectively. Both policy-gradient loss weights were set to 1.0, while the supervised and entropy regularization weights were set to 0.01 and 0.001, respectively. Joint training was performed on 32 NVIDIA A100 GPUs for 2,000 steps, taking approximately 40 hours. \blue{We used AdamW to optimize both the router and generator, with learning rates of $10^{-4}$ and $10^{-6}$, respectively.}

\subsection{Evaluation Metrics}
\label{sec:metrics}

Following previous work~\cite{myronenko2026nvreasonct3dvisuallanguage,liang2026embeddingbottleneckadaptiveretrievalaugmented,mao2026ct},
we use dataset-specific evaluation metrics.

\textbf{CT-RATE.}
For NLG evaluation, we report BLEU-1/4~\cite{papineni2002bleu},
ROUGE-L~\cite{lin2004rouge}, and METEOR~\cite{banerjee2005meteor}.
For clinical evaluation, we report clinical efficacy
(F1, precision, and recall) and RadGraph-F1~\cite{delbrouck2022improving}.

\textbf{RAD-ChestCT.}
We evaluate clinical efficacy using F1, precision, and recall
over the mapped abnormality labels.

\textbf{Merlin.}
For NLG evaluation, we report BLEU-4~\cite{papineni2002bleu},
ROUGE-L~\cite{lin2004rouge}, and BERTScore~\cite{zhang2019bertscore}.
For clinical evaluation, we report RadGraph-F1~\cite{delbrouck2022improving}.
We additionally conducted a blinded reader study with three \blue{radiology residents} on 50 abdominal CT cases. Each case included the CT volume, ground-truth report, and two anonymized reports generated by RAGOR-CT and NV-REASON-CT~\cite{myronenko2026nvreasonct3dvisuallanguage}.
The radiologists assessed clinical accuracy and determine which
generated report is better or whether the two are comparable.

\subsection{Comparison with State-of-the-Art Methods}
\label{sec:sota}

\begin{table*}[t]
    \centering
\caption{Report-generation performance on CT-RATE.
Baseline results are taken from the original publications.}
    \label{tab:chest_comparison}

    \small
    \setlength{\tabcolsep}{3pt}
    \renewcommand{\arraystretch}{1.12}

    \begin{tabular*}{\textwidth}{@{\extracolsep{\fill}}l*{8}{c}@{}}
        \toprule
        \multirow{2}{*}{Method}
        & \multicolumn{3}{c}{Clinical Efficacy}
        & \multirow{2}{*}{RadGraph-F1}
        & \multicolumn{4}{c}{NLP} \\
        \cmidrule(lr){2-4}
        \cmidrule(lr){6-9}
        & F1 & P & R & & B-1 & B-4 & R-L & MET \\
        \midrule

        CT2Rep~\cite{hamamci2024ct2rep}
        & 0.160 & 0.435 & 0.128
        & 0.267 & 0.372 & 0.213 & -- & 0.197 \\

        Merlin~\cite{blankemeier2026merlin}
        & 0.160 & 0.295 & 0.112
        & -- & 0.231 & 0.099 & -- & 0.148 \\

        CT-CHAT~\cite{hamamci2026generalist}
        & 0.184 & 0.450 & 0.158
        & 0.200 & 0.498 & -- & \textbf{0.581} & 0.311 \\

        BTB3D~\cite{hamamci2026better}
        & 0.258 & 0.260 & 0.260
        & -- & 0.439 & 0.213 & -- & 0.223 \\

        SAMF~\cite{hosseini2025slices}
        & -- & -- & --
        & -- & 0.440 & \textbf{0.261} & 0.417 & 0.417 \\

        CT-Agent~\cite{mao2026ct}
        & 0.420 & 0.423 & 0.477
        & -- & \textbf{0.502} & 0.231
        & \underline{0.490} & \underline{0.425} \\

        U-VLM~\cite{shi2026u}
        & 0.414 & 0.491 & 0.429
        & -- & 0.474 & \underline{0.256} & -- & -- \\

        AdaRAG-CT~\cite{liang2026embeddingbottleneckadaptiveretrievalaugmented}
        & 0.480 & 0.502 & \underline{0.520}
        & -- & 0.496 & 0.242 & 0.354 & 0.246 \\

        Suprijadi et al.~\cite{suprijadi2026resolution}
        & 0.495 & \underline{0.528} & 0.467
        & -- & 0.460 & 0.203 & 0.280 & 0.235 \\

        NV-REASON-CT~\cite{myronenko2026nvreasonct3dvisuallanguage}
        & \textbf{0.592} & -- & --
        & -- & -- & 0.115 & 0.214 & 0.192 \\

        RAD3D-Prefix~\cite{sharma2026revisiting}
        & -- & -- & --
        & \underline{0.288} & -- & --
        & 0.426 & \textbf{0.469} \\

        Balancing Retrieved~\cite{HenYue_Balancing_MICCAISAT2026}
        & 0.348 & -- & --
        & 0.284 & -- & -- & 0.388 & 0.361 \\

        \midrule
        \textbf{RAGOR-CT (ours)}
        & \underline{0.517} & \textbf{0.551} & \textbf{0.537}
        & \textbf{0.302} & \underline{0.500}
        & 0.247 & 0.360 & 0.225 \\
        \bottomrule
    \end{tabular*}
\end{table*}

\begin{table}[t]
    \centering
\caption{External clinical evaluation on RAD-ChestCT.
Baseline results are taken from the original publications.}
    \label{tab:external_comparison}

    \footnotesize
    \setlength{\tabcolsep}{3pt}
    \renewcommand{\arraystretch}{1.12}

    \begin{tabular*}{\columnwidth}{@{\extracolsep{\fill}}lccc@{}}
        \toprule
        Method
            & F1 
        & P
        & R \\
        \midrule

        CT-CHAT~\cite{hamamci2026generalist}
        & 0.182 & 0.382 & 0.171 \\

        BTB3D~\cite{hamamci2026better}
        & 0.266 & 0.272 & 0.329 \\

        RadFM~\cite{wu2025towards}
        & 0.069 & 0.283 & 0.044 \\

        M3D-LaMed~\cite{Bai2024M3DA3,bai2026exact}
        & 0.113 & 0.269 & 0.080 \\

        DCP-PD~\cite{wang2026enhancing}
        & 0.395 & 0.443 & 0.418 \\

        EXACT-CHAT~\cite{bai2026exact}
        & 0.289 & 0.469 & 0.298 \\

        NV-REASON-CT~\cite{myronenko2026nvreasonct3dvisuallanguage}
        & \textbf{0.4854} & \textbf{0.5101} & \textbf{0.4943} \\

        \midrule
        \textbf{RAGOR-CT (ours)}
        & \underline{0.4218} & \underline{0.4938}
        & \underline{0.4900} \\
        \bottomrule
    \end{tabular*}
\end{table}
\begin{table}[t]
    \centering
\caption{Report-generation performance on Merlin.
Baseline results are taken from the original publications.}
    \label{tab:abdominal_comparison}

    \footnotesize
    \setlength{\tabcolsep}{2.5pt}
    \renewcommand{\arraystretch}{1.12}

    \begin{tabular*}{\columnwidth}{@{\extracolsep{\fill}}lcccc@{}}
        \toprule
        Method & BLEU-4 & ROUGE-L & BERTScore & RadGraph-F1 \\
        \midrule

        Med3DVLM~\cite{Bai2024M3DA3}
        & 0.004 & 0.079 & 0.256 & 0.010 \\

        MedGemma 1.5~\cite{sellergren2026medgemma}
        & \underline{0.124} & 0.106 & 0.361 & 0.032 \\

        Merlin~\cite{blankemeier2026merlin}
        & 0.063 & 0.285 & 0.551 & 0.237 \\

        Jolia~\cite{khlaut2026jolia}
        & 0.119 & 0.323 & 0.567 & 0.317 \\

        NV-REASON-CT~\cite{myronenko2026nvreasonct3dvisuallanguage}
        & 0.077 & \textbf{0.336}
        & \underline{0.579} & \underline{0.322} \\

        \midrule
        \textbf{RAGOR-CT (ours)}
        & \textbf{0.140} & \underline{0.332}
        & \textbf{0.579} & \textbf{0.374} \\
        \bottomrule
    \end{tabular*}
\end{table}

\begin{table}[t]
    \centering
    \caption{Blinded reader study on 50 abdominal CT cases.
    Three \blue{readers} independently compare RAGOR-CT and
    NV-REASON-CT in terms of clinical accuracy.
    Results are reported as counts.}
    \label{tab:reader_study}

    \footnotesize
    \setlength{\tabcolsep}{4pt}
    \renewcommand{\arraystretch}{1.15}

    \begin{tabular*}{\columnwidth}{@{\extracolsep{\fill}}lccc@{}}
        \toprule
        Reader
        & RAGOR-CT $\uparrow$
        & Comparable
        & NV-REASON-CT $\uparrow$ \\
        \midrule

        \blue{Reader 1}
        & 46 & 2 & 2 \\

        \blue{Reader 2}
        & 36 & 12 & 2 \\

            \blue{Reader 3}
        & 17 & 27 & 6 \\

        \bottomrule
    \end{tabular*}
\end{table}

\begin{table}[!t]
    \centering
    \caption{Ablation study of RAGOR-CT on the CT-RATE
    validation set. All variants are trained separately.}
    \label{tab:ablation}

    \small
    \setlength{\tabcolsep}{3pt}
    \renewcommand{\arraystretch}{1.12}

    \begin{tabular}{lcccc}
        \toprule
        Method & Clinical F1 & RadGraph-F1 & B-4 & R-L \\
        \midrule

        Base (w/o Retrieval)
        & 0.455 & 0.248 & 0.205 & 0.315 \\

        Img2Img Only
        & 0.496 & 0.280 & 0.227 & 0.330 \\

        Txt2Txt Only
        & 0.492 & 0.285 & 0.235 & 0.340 \\

        \blue{Img2Img + Txt2Txt}
        & {0.497} &  \underline{0.295}
        & {0.229} & {0.345} \\

        w/o Clinical Reranker
        & 0.474 & 0.271 & 0.215 & 0.317 \\

        Base-query Txt2Txt
        & \underline{0.499} & {0.291}
        & \underline{0.244} & \underline{0.352} \\

        \midrule
        \textbf{RAGOR-CT (Full)}
        & \textbf{0.517} & \textbf{0.302}
        & \textbf{0.247} & \textbf{0.360} \\

        \bottomrule
    \end{tabular}
\end{table}
\begin{table}[t]
    \centering
\caption{Organ-level clinical F1 before and after clinical
reranking on the CT-RATE validation set.
$\Delta$ denotes the improvement.
Scores after reranking are shown in bold.}
    \label{tab:reranking}

    \footnotesize
    \setlength{\tabcolsep}{2.5pt}
    \renewcommand{\arraystretch}{1.12}

    \begin{tabular*}{\columnwidth}
        {@{\extracolsep{\fill}}l*{6}{c}@{}}
        \toprule
        & \multicolumn{3}{c}{Img2Img}
        & \multicolumn{3}{c}{Txt2Txt} \\
        \cmidrule(lr){2-4}
        \cmidrule(lr){5-7}
        Organ
        & Before & After & $\Delta$
        & Before & After & $\Delta$ \\
        \midrule

        Lung
        & 0.438 & \textbf{0.549} & $+0.110$
        & 0.377 & \textbf{0.531} & $+0.154$ \\

        Heart
        & 0.823 & \textbf{0.884} & $+0.061$
        & 0.763 & \textbf{0.884} & $+0.120$ \\

        Esophagus
        & 0.779 & \textbf{0.866} & $+0.087$
        & 0.814 & \textbf{0.866} & $+0.053$ \\

        Aorta
        & 0.758 & \textbf{0.826} & $+0.068$
        & 0.641 & \textbf{0.824} & $+0.184$ \\

        \bottomrule
    \end{tabular*}
\end{table}

We compare RAGOR-CT with existing state-of-the-art methods for 3D CT report generation. Baseline results are taken from the original publications.

\textbf{CT-RATE.}
As shown in Table~\ref{tab:chest_comparison}, RAGOR-CT
achieves the highest reported precision (0.551),
recall (0.537), and RadGraph-F1 (0.302) among the
compared methods. It also achieves the second-highest
clinical F1 (0.517) and BLEU-1 (0.500). 
These results show competitive clinical accuracy,
although some existing methods achieve higher
language-generation scores.

\textbf{RAD-ChestCT.}
Table~\ref{tab:external_comparison} presents the external
clinical evaluation. RAGOR-CT achieves F1,
precision, and recall of 0.4218, 0.4938, and 0.4900,
respectively, ranking second among the reported results
for all three metrics. These results suggest promising
cross-institutional generalization.

\textbf{Merlin.}
As shown in Table~\ref{tab:abdominal_comparison},
RAGOR-CT achieves a BLEU-4 score of 0.1397,
BERTScore of 0.579, and RadGraph-F1 of 0.3741,
the highest reported values in the table.
Its ROUGE-L score of 0.332 is slightly below
NV-REASON-CT (0.336). These results suggest that
the proposed framework is also effective for
abdominal CT report generation.
\blue{The reader study results are summarized in
Table~\ref{tab:reader_study}. All three readers favored RAGOR-CT over NV-REASON-CT. Readers 1 and 2 preferred RAGOR-CT in 46 and 36 of 50 cases, while Reader 3 rated most cases as comparable but still favored RAGOR-CT more often.}

\subsection{Ablation Studies}
\label{sec:ablation}

Table~\ref{sec:ablation} presents the ablation results for the full model and six separately trained variants on the CT-RATE validation set.
\textbf{Base} uses no retrieval.
\textbf{Img2Img Only} and \textbf{Txt2Txt Only} restrict retrieval to a single modality.
\textbf{Img2Img + Txt2Txt} uses evidence from both retrieval modalities without router selection.
\textbf{w/o Clinical Reranker} selects evidence using cosine similarity alone.
\textbf{Base-query Txt2Txt} uses the matched base-generated query as evidence instead of the paired ground-truth paragraph.

The full model achieves the highest clinical F1 and RadGraph-F1,
improving over Base from 0.455 to 0.517 and from 0.248 to 0.302,
respectively.
Both Img2Img-only and Txt2Txt-only variants outperform Base.
Combining both modalities without learned routing further improves
RadGraph-F1 to 0.295 but remains below the full model.
Removing clinical reranking reduces clinical F1 and RadGraph-F1
to 0.474 and 0.271, respectively.
Using retrieved base-generated queries as evidence also lowers
performance, supporting the use of paired ground-truth paragraphs.
The full model also achieves the highest BLEU-4 and ROUGE-L.
Together, these results support the benefits of dual-modality retrieval,
clinical reranking, paired reference evidence, and learned routing.

\begin{figure*}[t]
    \centering
    \includegraphics[width=\textwidth]{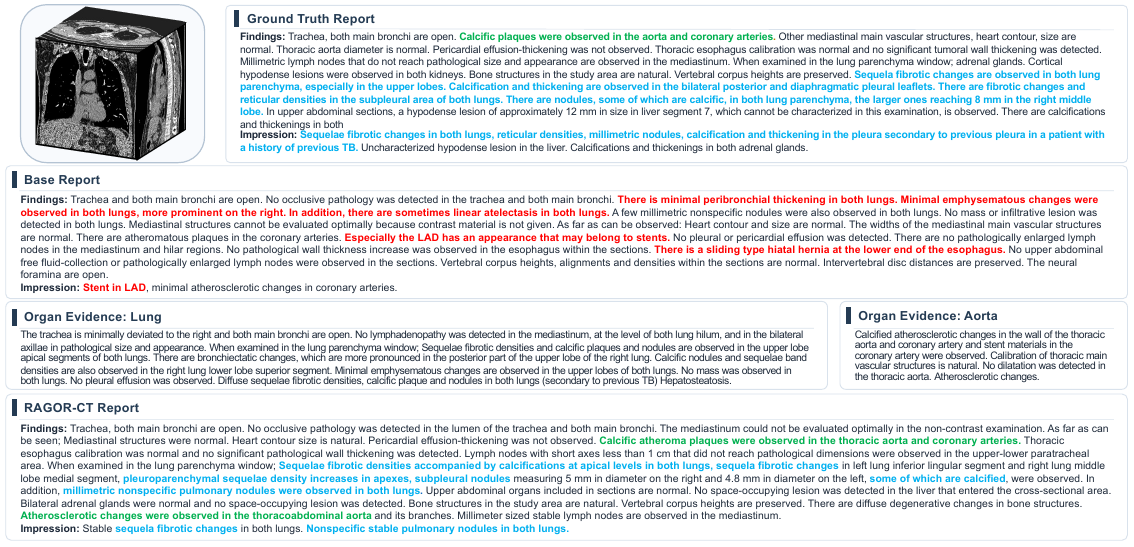}
\caption{
\textbf{Qualitative comparison on CT-RATE.}
We show the input CT, reference report, baseline report,
retrieved evidence, and RAGOR-CT report.
Red marks baseline statements unsupported by the reference.
Blue and green highlight lung and aorta findings, respectively,
in the reference and RAGOR-CT reports.
}
\label{fig:qualitative_chest}

\end{figure*}

\subsection{Clinical Reranking Analysis}
\label{sec:reranking_analysis}

Table~\ref{tab:reranking} compares organ-level clinical F1
before and after reranking for both retrieval modalities
on the CT-RATE validation set.
Reranking improves clinical agreement across all four organs.
For the lungs, F1 increases from 0.438 to 0.549 for Img2Img
and from 0.377 to 0.531 for Txt2Txt.
Txt2Txt retrieval also shows a substantial improvement for
the aorta, from 0.641 to 0.824.
These results indicate that clinical reranking selects better evidence.

\subsection{Qualitative Analysis}
\label{sec:qualitative}

Figure~\ref{fig:qualitative_chest} presents a qualitative comparison
with the retrieved lung and aortic evidence.
The baseline reports pulmonary nodules and coronary atherosclerosis
but misses prominent bilateral fibrotic changes and aortic
calcification. It also introduces reference-unsupported findings,
including emphysema, peribronchial thickening, a suspected LAD stent,
and hiatal hernia.
The retrieved lung evidence describes bilateral apical fibrosis
and calcified pulmonary nodules, providing reference-consistent
information absent from the baseline.
The aortic evidence similarly includes thoracic aortic and coronary
calcifications, but also contains a coronary stent description
unsupported by the reference.
Thus, the retrieved context contains both relevant and mismatched
clinical information.
The final RAGOR-CT report better captures bilateral fibrotic changes,
calcified pulmonary nodules, and aortic/coronary calcific plaques,
without repeating several unsupported findings from the baseline
or retrieved passages.
These observations are consistent with selective evidence use:
the final report achieves better coverage of reference-supported
pulmonary and vascular findings rather than simply reproducing
the retrieved descriptions. 

\section{Conclusion}
\label{sec:conclusion}

We presented RAGOR-CT, an organ-wise retrieval-augmented framework
that jointly learns where and how to retrieve and how to use the
selected evidence for 3D CT report generation.
The framework combines clinical reranking with a shared router
that selects image-based retrieval, text-based retrieval, or no
retrieval for each organ.
By separating text matching from evidence provision, it uses
base-generated organ descriptions as retrieval keys and their
paired ground-truth paragraphs as evidence from a training-only bank.
Joint online reinforcement learning aligns retrieval decisions
with report generation: organ- and report-level clinical rewards
guide the router, while separately normalized clinical and language
rewards, together with supervised cross-entropy, optimize the generator.
Experiments on CT-RATE, RAD-ChestCT, and Merlin demonstrate the
effectiveness of RAGOR-CT for chest and abdominal CT reporting. Although RAGOR-CT was suboptimal in clinical F1 compared to NV-REASON-CT on the chest dataset due to much less visual tokens constrained by the computing resources, it achieved better performance on the abdominal dataset. Furthermore, the proposed RAG framework is generalizable and can be incorporated into other models.
These results highlight the value of optimizing evidence selection
and evidence use together based on the quality of the resulting reports.




\bibliographystyle{unsrtnat}
\bibliography{main}

\end{document}